\RequirePackage{fix-cm}
\documentclass[10pt]{article}
\PassOptionsToPackage{nopatch=footnote}{microtype}
\usepackage[citestyle=numbers]{colab}

\newcommand{\ColabPanel}[3]{%
  \begin{minipage}[t]{#2\linewidth}
    \kern0pt 
    \captionsetup{type=#1,justification=raggedright,singlelinecheck=false}%
    \input{#3}%
  \end{minipage}%
}

\hypersetup{
  pdftitle={ICLDuo: Dual-System Robotic In-Context Learning via Human-to-Robot Video Translation},
  pdfauthor={Ziyu Wei, Ziqin Wang, Liyao Wang, Yulu Gao, Bo Wang, Zhigang Li, and Si Liu}
}

\title{ICLDuo: Dual-System Robotic In-Context Learning\\
via Human-to-Robot Video Translation}
\author{%
  Ziyu Wei$^{1}$ \quad
  Ziqin Wang$^{1}$ \quad
  Liyao Wang$^{1}$ \quad
  Yulu Gao$^{1}$ \quad
  Bo Wang$^{2}$ \quad
  Zhigang Li$^{2}$ \quad
  Si Liu$^{1,\dagger}$\\[6pt]
  {\normalsize $^{1}$ Beihang University, Beijing, China
   \qquad $^{2}$ Huawei Technologies Ltd., Beijing, China}\\[3pt]
  {\small $^{\dagger}$ Corresponding author. \ \texttt{liusi@buaa.edu.cn}}%
}
\labname{Colab}
\colabdate{December 2026}
\githuburl{https://github.com/jobswei/ICLDuo}
\colabrunningtitle{ICLDuo: Dual-System Robotic In-Context Learning}

\begin{document}
\maketitle
\begin{colababstract}
Recently, human demonstration videos have gained attention in robot learning for their ability to capture hand–object interactions at scale. A promising application is robotic in-context learning, where videos provide richer task specifications than language alone.
However, end-to-end policies often require costly human–robot video pairs with action labels, while agent-based systems can lose motion detail when converting demonstrations into text or action plans.
We introduce \textbf{ICLDuo}, a dual-system framework for robotic in-context learning that comprises two modules. 
Given the robot's initial observation, \textbf{ICLDuo-Brain} translates a human demonstration into a scene-aligned robot reference video, while \textbf{ICLDuo-Act} uses this reference and live observations to jointly predict future frames and action chunks. 
Separating video translation from action prediction allows Brain to learn from human--robot video pairs and Act from robot video--action trajectories.
We also introduce \textbf{SceneDuo}, a dataset with multiple tasks sharing the same initial scene, to encourage demonstration following.
On seven unseen RoboTwin tasks, ICLDuo achieves $60.05\%$ mean success, exceeding the strongest baseline by $13.10$ percentage points.
On three real-world tasks evaluating grounding, trajectory understanding, and instruction following, it improves success over the strongest baseline by $40.0$, $10.0$, and $33.3$ percentage points, respectively.
Ablations show complementary pretraining gains and benefits of robot-video conditioning over text and direct human-video inputs.

\vspace{0.4cm}
\colablinks
\end{colababstract}

\noindent\begin{minipage}{\textwidth}
  \centering
  \captionsetup{type=figure}
  \includegraphics[width=\linewidth]{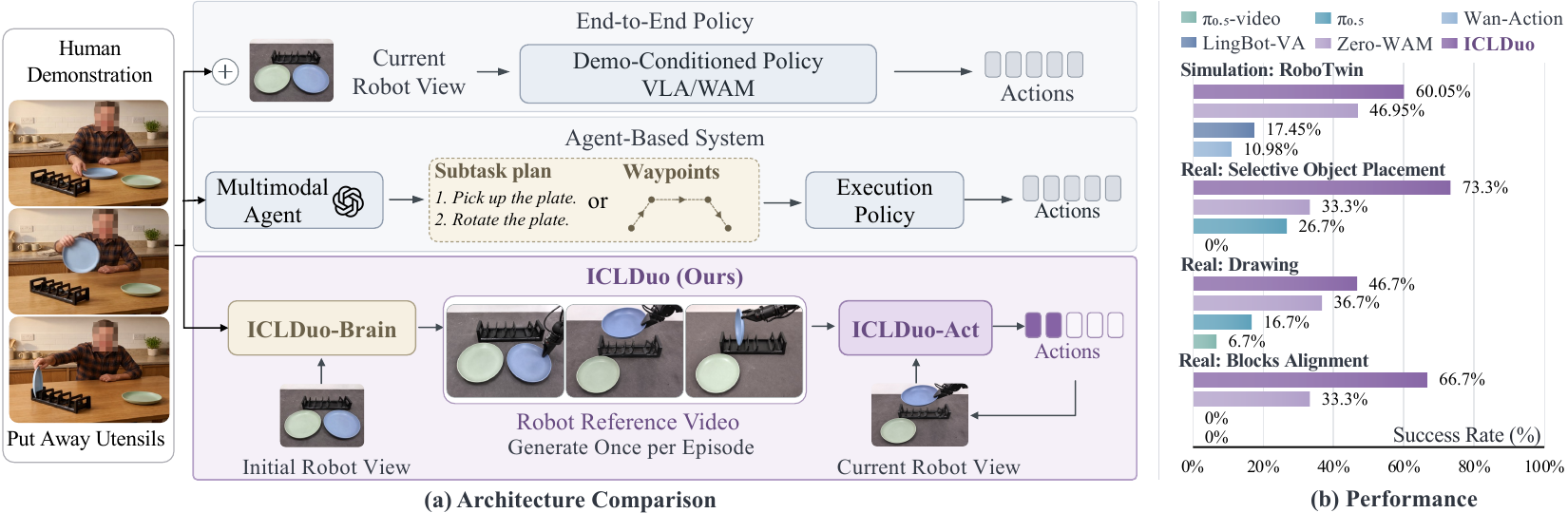}
  \caption{
    (a) ICLDuo translates human demonstrations into robot reference videos adapted to the current scene and follows it using fresh observations.  Decoupling cross-embodiment transfer from closed-loop action generation through an explicit video interface.
    (b) Experiments on both simulated and real-world tasks show the effectiveness of ICLDuo.}
  \label{fig:iclduo_teaser}
  \vspace{0.4cm}
\end{minipage}\par

\vspace{-0.5cm}
\section{Introduction}
\label{sec:intro}

%
%
%
Egocentric human videos capture rich object interactions, manipulation sequences, and changes in the environment, making them an important data source for scaling robot learning~\cite{grauman2022ego4d,zheng2026egoscale,ma2026openhumanwam,dyna2026dyna2}.
Recent work has increasingly explored how to use egocentric human videos for robot learning~\cite{nair2023r3m,wu2024gr1,yang2025egovla,ma2023vip,srirama2024hrp}, with robotic in-context learning~\cite{generalist2026gen15,skild2026s1,shah2025mimicdroid,zhu2026humanprompt} emerging as a prominent application.
Video demonstrations convey more task detail than text alone, showing which objects to manipulate, how they move relative to one another, and the intermediate states they pass through~\cite{jain2024vid2robot,li2026simpleicl,hu2026pewam,tang2025trajskill}.
These cues clarify the intended manipulation and can help the robot reproduce it more faithfully when operating in a new scene~\cite{papagiannis2024rx,jang2022bcz,xu2023xskill}.

{
Several methods formulate demonstration following as end-to-end policy learning.
Zero-WAM~\cite{zhou2026zerowam} and HOST~\cite{chen2026host}, for example, map human demonstrations and robot observations directly to robot actions.
A single policy must infer the intended interaction from human motion and reproduce it with a different embodiment.
Learning both capabilities jointly typically requires aligned human videos, robot videos, and actions.
Collecting such triplets at scale is costly~\cite{xie2025human2robot,chen2025vivla,park2026watch}, and limited training data can lead to overfitting.
When recent robot observations suffice to predict the next action during training, the policy may also learn to ignore the demonstration and fail when the video is needed to disambiguate the task.
Alternatively, agent-based systems decouple demonstration interpretation from action generation.
A pretrained multimodal model interprets the human video~\cite{cheng2026gptpolicy,jia2026agp} and guides a separate execution policy through text or discrete action plans~\cite{chen2026showharness}. This
interface can omit dynamic visual cues such as contact transitions, relative object motion, and intermediate states, leaving the execution policy with an incomplete specification of the intended manipulation.
These limitations raise a key question for robotic in-context learning. \textit{How can we rely less on fully paired training data while still conveying the dynamic visual cues that guide execution?}
}

%
{To this end, we introduce \textbf{ICLDuo}, a dual-system framework for robotic in-context learning that connects demonstration interpretation with action generation through robot reference videos.
As shown in~\Cref{fig:iclduo_teaser}(a), given a human demonstration and the robot's initial observation, \textbf{ICLDuo-Brain} generates a reference video of the robot performing the demonstrated task in its current scene. Built on a pretrained video generator, it concatenates the human video latents with noisy robot video latents and incorporates DINOv2~\cite{oquab2023dinov2} features through cross-attention to preserve fine-grained visual and motion cues.}
%
{
\textbf{ICLDuo-Act} is a world-action model that uses the reference video and current observations to jointly predict future frames and action chunks in a receding-horizon manner.
Compared with an inverse dynamics model that converts the entire reference video into an action sequence in one pass, ICLDuo can use the fresh observations to correct execution errors as they occur, helping limit error accumulation over long horizons.}

{The dual-system architecture separates human-to-robot video translation from closed-loop action generation.
ICLDuo-Brain can draw on priors about object motion and interaction acquired through large-scale video pretraining~\cite{wan2025wan,wu2024gr1}, then use a small set of paired human and robot videos to learn how to transfer demonstrations to the robot’s current scene.
ICLDuo-Act can reuse robot video–action trajectories from existing VLA datasets~\cite{agibot2025world,wu2025robomind} to learn to follow robot reference videos.
The two modules can thus improve independently as their training datasets grow, reducing reliance on examples that align human videos, robot videos, and actions.
This modular design also lends itself to integration with agent harnesses~\cite{jia2026agp,chen2026showharness}.
ICLDuo-Brain could be built on a larger general-purpose video generator, leveraging its pretrained capabilities to improve reference video quality.
Both ICLDuo-Brain and ICLDuo-Act could be exposed as tools through the Model Context Protocol~\cite{mcp2025tools}, allowing the harness to invoke them on demand.
Given a robot manipulation task, the harness could decide when to invoke in-context learning based on the task’s complexity, then coordinate demonstration selection, reference video generation, and closed-loop execution.}

To help models better understand and follow human demonstrations, we introduce \textbf{SceneDuo}, a dataset in which multiple tasks share the same initial scene.
It includes robot trajectories with action labels and human demonstration videos.
Across $577$ shared-scene groups, the dataset provides $1,037$ task pairs sharing the same scene.
Robot episodes and human demonstrations are matched at the task level rather than one-to-one at the episode level to encourage the generalization of demonstration understanding.

We evaluate ICLDuo in both simulation and real-world experiments.
As shown in~\Cref{fig:iclduo_teaser}(b), on seven unseen RoboTwin~\cite{chen2025robotwin} tasks, ICLDuo achieves a mean success rate of $60.05\%$, a gain of $13.10$ percentage points over the strongest baseline, which achieves $46.95\%$.
Three real-world tasks are designed to evaluate generalization in grounding, trajectory understanding, and instruction following.
ICLDuo achieves success rates of $73.3\%$, $46.7\%$, and $66.7\%$, with gains of $40.0$, $10.0$, and $33.3$ percentage points over the strongest baseline, respectively.
Ablations show complementary gains from independently pretraining Brain and Act, and better alignment with demonstration intent when combining channel concatenation with DINOv2 cross-attention.
Robot-video conditioning outperforms both text and direct human-video conditioning.
ICLDuo-Brain also produces more effective reference videos for action execution than the evaluated agent baseline, suggesting its potential as a component in existing agent systems.

\section{Related Work}
\label{sec:related_work}

\subsection{Learning from Human Videos}
\label{sec:related_human_videos}

Egocentric human video pretraining provides visual and motor priors~\cite{ma2023vip,srirama2024hrp,zheng2026egoscale}.
Open-HumanWAM~\cite{ma2026openhumanwam} and Dyna-2~\cite{dyna2026dyna2} pretrain world-action models on 50,000 and one million hours of human video, respectively.
However, egocentric video pretraining does not always improve downstream performance~\cite{jeong2026huro}.
Human videos also specify behaviors for robot imitation.
MimicPlay~\cite{wang2023mimicplay} learns latent plans from future 3D hand trajectories, while XSkill~\cite{xu2023xskill} and TrajSkill~\cite{tang2025trajskill} guide actions with shared skill prototypes and sparse 2D trajectories, respectively.
Even with staged training, dependence on upstream representations limits independent scaling of robot video and action data.
Collecting human demonstrations in the robot's task environment further limits usable videos.

\subsection{Robotic In-Context Learning}
\label{sec:related_robotic_icl}

Robot trajectories are common task prompts in robotic ICL~\cite{fu2024icrt,vosylius2024instantpolicy,ding2026contextflow,qian2026synthicl,sridhar2025ricl,yang2026icivla,patel2026bpp}.
ICL also offers a new use for human video by letting a person demonstrate a task in one scene for a robot to perform in another~\cite{jain2024vid2robot,shah2025mimicdroid,zhou2026zerowam}.
Policies learn from matched or contrasting demonstrations~\cite{shah2025mimicdroid,park2026watch,li2026simpleicl} or track object motion~\cite{hu2026pewam}.
Zero-WAM~\cite{zhou2026zerowam} predicts video chunks at multiple future offsets to encourage demonstration following, while HOST~\cite{chen2026host} aligns robot progress with demonstration stages.
Scaling paired supervision requires human videos matched to action-labeled robot trajectories~\cite{jain2024vid2robot,li2026simpleicl,zhou2026zerowam,chen2026host}.
Execution also depends on upstream representations in Zhu et al.~\cite{zhu2026humanprompt} and DreamX~\cite{kim2026dreamx}, which use frozen video features and latent actions, respectively.
ICLDuo uses a reference video in the target scene to separate planning from control. Its planner can pretrain on egocentric video and learn translation from human--robot video pairs without action labels, while its controller trains on robot videos and actions.

Web-scale pretraining supports VLA generalization~\cite{zitkovich2023rt2}, and multimodal agents can interpret demonstrations~\cite{cheng2026gptpolicy,liu2026roboicl}.
Many agents require robot actions or states~\cite{yin2024roboprompt,palma2026bicicle,wang2026tactileeta,liu2026roboicl,bao2026rvicl}.
Some agents accept human videos directly~\cite{papagiannis2024rx,jia2026agp,cheng2026gptpolicy}.
GPT-Policy~\cite{cheng2026gptpolicy} converts unlabeled demonstrations into Cartesian pose and gripper commands, potentially omitting object motion during contact.
The ICLDuo controller receives both live observations and a video reference showing how the object should move.

\subsection{Human-to-Robot Video Transfer}
\label{sec:related_video_transfer}

Human2Robot~\cite{xie2025human2robot} predicts robot motion from synchronized demonstrations and decodes actions from video features.
Other methods render~\cite{h2raug2025,phantom2025,masquerade2025} or generate~\cite{xhumanoid2025,robotryon2026,ci2025h2rgrounder,mimicdreamer2025} robots in the source scene, sometimes also recovering robot states or actions~\cite{roboedit2026,egoengine2026}.
Mitty~\cite{song2025mitty} temporally concatenates human and robot VAE latents and applies bidirectional attention.
Texture cues in the VAE latents help preserve the original background when replacing a human hand with a robot arm. In a different scene, however, those same cues can make it harder to identify the hand--object interaction the robot should reproduce.
ICLDuo first concatenates human and noisy robot video latents along the channel dimension to strengthen input conditioning. Cross-attention layers throughout the denoiser then inject framewise DINOv2~\cite{oquab2023dinov2} demonstration features to convey object and motion semantics.

\section{Dataset}
\label{sec:training_data}
\begin{figure}[tbp]
  \centering
  \begin{minipage}[c]{.648\linewidth}
    \includegraphics[trim=0bp 125bp 0bp 0bp,clip,width=\linewidth]{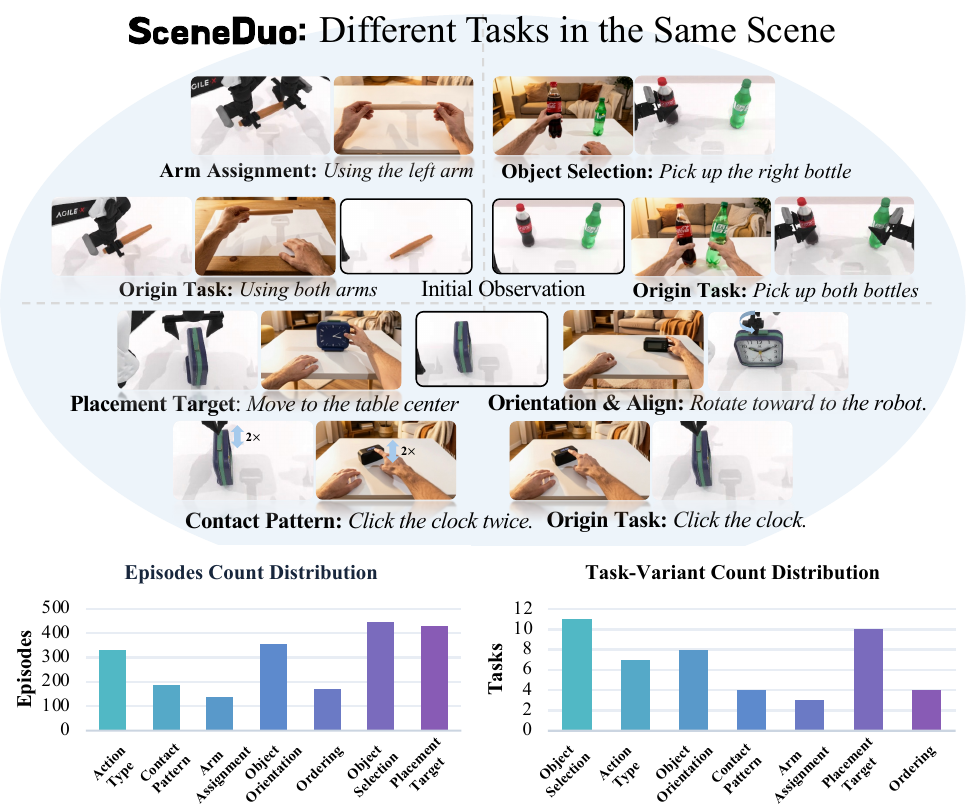}
  \end{minipage}\hfill
  \begin{minipage}[c]{.337\linewidth}
    \includegraphics[trim=0bp 0bp 233bp 268bp,clip,width=\linewidth]{figures/data.pdf}
    \par\medskip
    \includegraphics[trim=233bp 0bp 0bp 268bp,clip,width=\linewidth]{figures/data.pdf}
  \end{minipage}
  \caption{\textbf{SceneDuo.} The examples on the left show human demonstrations and robot executions for different tasks that share an initial scene. The plots on the right show episode counts (top) and task-variant counts (bottom) for each of the seven task attributes.}
  \label{fig:sceneduo}
\end{figure}

When a scene is repeatedly associated with one task during training, the model may learn to predict the most common task from the robot's initial image alone. To encourage ICLDuo-Brain to follow the human demonstration, we introduce \textbf{SceneDuo}, a simulation dataset for pretraining in which the same initial scene supports several tasks. For example, in~\Cref{fig:sceneduo}, the two bottles start in the same positions, but one demonstration shows a person lifting both bottles and the other shows the person lifting only the right one. The robot's initial observation therefore leaves the intended behavior ambiguous, requiring the demonstration to specify what to manipulate and how.



\noindent\textbf{Dataset Construction.}
We construct task variants in RoboTwin~\cite{chen2025robotwin}. For variants that share an initial scene, we reuse the source episode's random seed to preserve the object layout, initial robot state, and camera setup. We vary one or more of seven task attributes: (1)~\emph{Object selection} specifies which objects to manipulate; (2)~\emph{Action type} specifies the operation, such as pressing or moving; (3)~\emph{Alignment and orientation} determines how objects should line up or face relative to a reference; (4)~\emph{Contact pattern} specifies the contact location, direction, or number of repetitions; (5)~\emph{Arm assignment} determines which arm or arms perform each operation; (6)~\emph{Placement target} specifies the destination or spatial relation, such as inside or beside a basket; and (7)~\emph{Ordering} specifies the spatial order of objects or the temporal order of actions. Each variant has a scripted policy, an instruction, and a success condition based on object states or interaction events. We retain trajectories that pass motion planning and task-specific success checks, and verify success again during replay for data collection. Variants requiring an additional prop are marked separately.


Following HumanGen~\cite{zhou2026zerowam}, we synthesize human demonstrations from robot first frames edited into human scenes or HumanGen frames.
An image-to-video model generates the manipulation conditioned on an initial frame and a motion description from vision-language analysis or manual prompting.
We review clips for semantic consistency and physical plausibility, then associate accepted demonstrations with robot trajectories of the same task variant for demonstration-conditioned video translation.

\noindent\textbf{Dataset Statistics.}
SceneDuo contains $2,058$ robot trajectories with 370,445 observation--action steps, spanning $47$ task variants derived from $27$ RoboTwin tasks. Each variant contains $20$-$50$ trajectories. The variants cover all seven task attributes, and $33$ ($70.2\%$) combine changes in multiple attributes.
Grouping trajectories by source task and generation seed identifies $577$ shared-scene groups, each containing two to four task variants. Together, these groups yield $1,037$ unordered pairs of distinct behaviors. The group and pair counts exclude the variant requiring an additional prop and the original RoboTwin trajectories.
SceneDuo also includes $724$ synthetic human demonstrations covering $33$ task variants and all seven primary attributes. The covered variants collectively contain $1,505$ robot trajectories.

\section{Method}
\label{sec:method}
\begin{figure}[tbp]
  \centering
  \includegraphics[width=\textwidth]{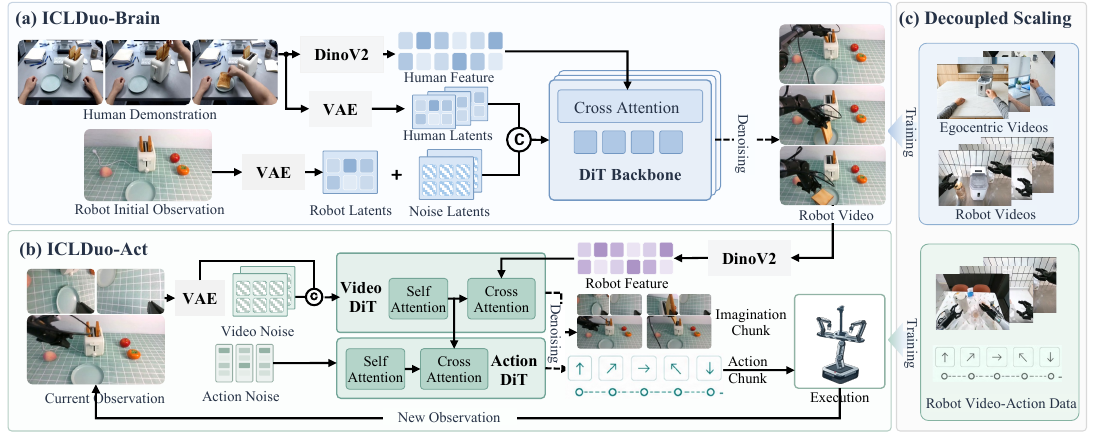}
  \caption{\textbf{ICLDuo overview.}
    (a) Given a human demonstration and the robot's initial image, ICLDuo-Brain generates a reference video showing how the robot performs the same task in its current scene.
    (b) ICLDuo-Act uses the reference video and the latest observation to predict the next few video frames and an action chunk. The robot executes the action chunk before taking a new observation.
    (c) The two modules can be scaled independently using their respective training data.
    }
  \label{fig:iclduo_method}
\end{figure}

\subsection{Overview}
\label{sec:problem}

Given a human demonstration $\mathcal{H}=(h_1,\ldots,h_M)$, the goal
of robotic in-context learning is to reproduce the demonstrated
manipulation in the robot's current scene. ICLDuo uses a robot reference
video to connect demonstration translation with closed-loop execution.

Before execution, ICLDuo-Brain takes the demonstration $\mathcal{H}$
and the robot's initial observation $o_0$ to generate a reference
video $\widehat{\mathcal{R}}$ aligned with the robot's scene.
\begin{equation}
  \widehat{\mathcal{R}} \sim
  \pi_{\mathrm{brain}}(\mathcal{R} \mid \mathcal{H}, o_0).
  \label{eq:brain_factor}
\end{equation}

The reference remains fixed throughout the episode. At each replanning
step $t$, ICLDuo-Act combines $\widehat{\mathcal{R}}$ with the latest
robot observation $o_t$ to jointly predict future frames
$\widehat{\mathcal{O}}_t$ and an action chunk
$\widehat{A}_t \in \mathbb{R}^{h \times d_a}$, where $h$ is the action
horizon and $d_a$ is the action dimension.
\begin{equation}
  (\widehat{\mathcal{O}}_t, \widehat{A}_t) \sim
  \pi_{\mathrm{act}}(\mathcal{O}_t,A_t \mid o_t,\widehat{\mathcal{R}}).
  \label{eq:act_factor}
\end{equation}

\subsection{ICLDuo-Brain}
\label{sec:base}

ICLDuo-Brain adapts a pretrained video generator for human-to-robot
video translation. The video backbone is initialized from
Wan2.2-TI2V-5B~\cite{wan2025wan}. We condition the denoiser on the demonstration
$\mathcal{H}$ at both the latent input and intermediate DiT blocks.

For a target length of $T$ frames, we resample $\mathcal{H}$ and encode
it with a frozen video VAE to obtain
$z^H \in \mathbb{R}^{N_t \times N_h \times N_w \times d_{\mathrm{vae}}}$.
The same VAE encodes the initial robot observation $o_0$ as $z^R_0$,
which remains fixed throughout denoising. Let $z^R_\sigma$ denote
the noisy latents for the remaining $N_t-1$ robot timesteps. We
concatenate the robot and human latents along the channel dimension
and project them to the DiT input width with a
$1\!\times\!1\!\times\!1$ convolution $P_\theta$.
\begin{equation}
\widetilde z_\sigma =
P_\theta\!\left(
    \left[\left[z^R_0; z^R_\sigma\right]_{\mathrm{time}};
    z^H\right]_{\mathrm{ch}}
\right).
\label{eq:latent_fusion}
\end{equation}
We initialize $P_\theta$ to copy the robot channels and assign zero
weight to the human channels, preserving the pretrained DiT's input
at initialization.

Within the DiT, robot video tokens attend to visual features of the
demonstration. A frozen DINOv2 encoder $\Phi$~\cite{oquab2023dinov2}
extracts patch features from each demonstration frame. We average-pool
neighboring patches spatially and apply a two-layer MLP $Q_\theta$ to
obtain $F_H = Q_\theta(\operatorname{Pool}(\Phi(\mathcal{H})))$.
After every fourth DiT block, a residual cross-attention layer uses
robot video tokens $u_\ell$ as queries and $F_H$ as keys and values.
\begin{equation}
u_\ell \leftarrow u_\ell +
\operatorname{Attn}_\ell(q=u_\ell, k=F_H, v=F_H).
\label{eq:human_attn}
\end{equation}
The added layers use spatiotemporal rotary position embeddings and
zero-initialized output projections.

\noindent\textbf{Training objective and frame sampling.}
We train ICLDuo-Brain with flow matching on robot latents after
the initial frame. Let $z^R_{>0}$ denote these clean latents. At noise
level $\sigma$, we construct the noisy latents and target velocity as
\begin{equation}
\begin{aligned}
z^R_\sigma &= (1-\sigma)z^R_{>0} + \sigma\epsilon,\\
v^\star &= \epsilon-z^R_{>0},
\qquad \epsilon\sim\mathcal{N}(0,I).
\end{aligned}
\label{eq:flow_noise}
\end{equation}
The denoiser predicts the velocity for these timesteps and is trained
with a noise-weighted mean squared error.
\begin{equation}
\mathcal{L}_{\mathrm{Brain}} =
\mathbb{E}\!\left[
w_B(\sigma)
\left\|v_\theta(\widetilde z_\sigma,\sigma,F_H)-v^\star\right\|^2
\right],
\label{eq:base_loss}
\end{equation}
where $w_B(\sigma)$ is the noise-dependent loss weight. At inference,
we initialize the latents after the initial frame with Gaussian noise
and denoise them with $z^R_0$ held fixed.

To support variable reference lengths, we vary $T$ across training
pairs. We sample a base frame count from the human video length, the
robot video length, or the mean robot video length for the task. After
rescaling and jitter, we adjust the count to a supported length $T$
and uniformly resample both videos over their full durations.

\subsection{ICLDuo-Act}
\label{sec:act}

ICLDuo-Act couples a video DiT and an action DiT to predict future
frames and the next action chunk from the current robot observation
and a reference video $\mathcal{R}_{\mathrm{ref}}$. We initialize the
video DiT from Wan2.2-TI2V-5B and the action DiT from random weights.
At deployment,
\emph{Brain generates the reference once, and Act reuses it throughout the
episode while updating its predictions from new observations}.

We encode the reference with frozen DINOv2 and spatially pool and
project its features to obtain
$F_R=Q_\phi(\operatorname{Pool}(\Phi(\mathcal{R}_{\mathrm{ref}})))$.
The video DiT attends to $F_R$ as in Eq.~\eqref{eq:human_attn}.
The action DiT uses self-attention among action tokens $u_a$ and
residual cross-attention to intermediate video tokens $u_\ell$,
which carry information from the observation and the reference.
\begin{equation}
u_a\leftarrow u_a+
\operatorname{Attn}
(q=\operatorname{AdaLN}(u_a,e(\sigma)),k,v=u_{\ell}),
\label{eq:action_attn}
\end{equation}
where AdaLN is adaptive layer normalization and $e(\sigma)$ is the noise-level embedding.
The normalized action tokens supply queries, the video tokens supply keys and values.

\noindent\textbf{Training objective.}
During training, we use the full video of a robot trajectory as the
reference. From the same trajectory, we extract a local video window
starting at time $t$ and its time-aligned action chunk. The first frame
provides the current observation, and $Z_t$ and $A_t$ denote the
window's VAE latents and the normalized action chunk, respectively.
We keep the first video latent clean as observation conditioning and
apply Eq.~\eqref{eq:flow_noise} to the subsequent video latents. For
actions, we corrupt the normalized chunk as
$A_t^\sigma=(1-\sigma)A_t+\sigma\epsilon_a$. Both branches share the
noise level $\sigma$ and draw independent Gaussian noise
$\epsilon_v$ and $\epsilon_a$, respectively. Both branches predict flow velocities.
We recover the clean video latents as
$\widehat{Z}_t^0 = Z_t^\sigma - \sigma v_\phi^v$ and supervise the
action velocity $v_\phi^a$ directly. The joint objective is
\begin{align}
\mathcal{L}_{\mathrm{Act}}=\mathbb{E}\big[&
\lambda_v w_V(\sigma)\|\widehat Z_t^0-Z_t\|_{>0}^{2}
\nonumber\\[-2pt]
&+\lambda_a\|v_\phi^a-(\epsilon_a-A_t)\|_{\mathrm{valid}}^{2}\big].
\label{eq:act_loss}
\end{align}
The video loss covers latent timesteps after the first, and the action
loss averages over valid elements. We train the two DiTs jointly with
the VAE and DINOv2 frozen.

\section{Experiments}
\label{sec:experiments}

\subsection{Implementation Details}
\label{sec:implementation}

We pretrain ICLDuo-Brain on human--robot video pairs from HumanGen and
SceneDuo, resizing the videos to $256\times320$ and using a
global batch size of $8$. We pretrain ICLDuo-Act on $146$ hours of dual-arm
robot trajectories drawn from InternData-A1~\cite{tian2025interndata},
AgiBot World~\cite{agibot2025world}, RoboCOIN~\cite{wu2025robocoin}, and
RoboMIND~\cite{wu2025robomind}, together with SceneDuo. For Act, we use a
global batch size of $256$, an action horizon of $h=36$, and a dual-arm
action dimension of $d_a=16$. We train both modules on NVIDIA H100 GPUs.
In Eq.~\eqref{eq:act_loss}, we use $\lambda_v=10$ for the video loss
and $\lambda_a=1$ for the action loss.

\subsection{Simulation Experiments}
\label{sec:simulation}
\begin{table}[tbp]
\centering
\caption{Success rates (\%, mean $\pm$ std.) on seven unseen RoboTwin tasks. Baseline results are from Zero-WAM~\cite{zhou2026zerowam}.}
\label{tab:robotwin_unseen}
\small
\begin{tabular*}{\linewidth}{@{\extracolsep{\fill}}lcccc@{}}
\toprule
Task & Wan-Action~\cite{zhou2026zerowam} & LingBot-VA~\cite{li2026lingbotva} & Zero-WAM~\cite{zhou2026zerowam} & ICLDuo \\
\midrule
Move Stapler Pad & $10.67\pm1.70$ & $23.33\pm\phantom{0}8.22$ & $69.14\pm2.93$ & $\mathbf{97.33\pm0.58}$ \\
Open Microwave & $\phantom{0}2.26\pm1.60$ & $29.33\pm10.66$ & $\mathbf{59.00\pm2.83}$ & $25.33\pm10.79$ \\
Place Bread Basket & $15.26\pm2.55$ & $17.33\pm\phantom{0}6.18$ & $35.00\pm3.74$ & $\mathbf{59.33\pm2.52}$ \\
Place Empty Cup & $38.33\pm2.05$ & $42.33\pm\phantom{0}7.85$ & $\mathbf{84.87\pm0.18}$ & $79.33\pm3.51$ \\
Place Object Scale & $\phantom{0}3.00\pm2.16$ & $\phantom{0}6.17\pm\phantom{0}4.87$ & $24.67\pm2.05$ & $\mathbf{69.00\pm1.00}$ \\
Stack Blocks Three & $\phantom{0}0.00\pm0.00$ & $\phantom{0}0.00\pm\phantom{0}0.00$ & $\mathbf{\phantom{0}9.00\pm2.16}$ & $\phantom{0}0.00\pm0.00$ \\
Stamp Seal & $\phantom{0}7.33\pm1.25$ & $\phantom{0}3.67\pm\phantom{0}2.49$ & $47.00\pm4.55$ & $\mathbf{90.00\pm3.46}$ \\
\midrule
Average & $10.98\pm1.07$ & $17.45\pm\phantom{0}1.40$ & $46.95\pm0.72$ & $\mathbf{60.05\pm2.94}$ \\
\bottomrule
\end{tabular*}
\end{table}

\noindent\textbf{Evaluation Protocol.}
We follow the task split of Zero-WAM~\cite{zhou2026zerowam} on
RoboTwin~\cite{chen2025robotwin}. We adapt ICLDuo-Act on $43$ training
tasks and evaluate on $7$ held-out tasks with $100$ episodes per task.
We exclude all seven evaluation tasks from robot-specific pretraining
for both modules and from RoboTwin post-training. ICLDuo-Brain uses its
pretrained weights directly to translate human demonstrations for the
held-out tasks. We report success rates for each task and their macro
average. The baseline scores in Table~\ref{tab:robotwin_unseen} are
reported by Zero-WAM.

\begin{figure}[tbp]
    \begin{minipage}[t]{.485\linewidth}
    \kern0pt    \captionsetup{type=figure,justification=raggedright,singlelinecheck=false}    \input{figures/tex/sim_stapler}  \end{minipage}\hfill
    \begin{minipage}[t]{.485\linewidth}
    \kern0pt    \captionsetup{type=figure,justification=raggedright,singlelinecheck=false}    \input{figures/tex/sim_scale}  \end{minipage}
\end{figure}

The held-out tasks span object relocation, articulated-object
manipulation, and multi-step stacking. For both ICLDuo and Zero-WAM,
a human video specifies the task at test time. The other two reported
baselines use language instructions. The benchmark thus
compares systems operating with their respective task inputs.
\noindent\textbf{Main Results.}
ICLDuo attains the highest success rate on four of the seven tasks.
Its mean success rate is $60.05\%$, exceeding Zero-WAM's $46.95\%$ by
$13.10$ percentage points. The largest gains are on placing an object
on the scale and stamping the seal, at $44.33$ and $43.00$ percentage
points, respectively. 
{Both tasks require grounding the demonstrated
action and its target in the current robot scene. 
These results suggest that, \emph{by translating the human demonstration into the robot reference video, ICLDuo-Brain helps ICLDuo-Act infer which object to move, where to move it, and how to act}.}

Figure~\ref{fig:sim_stapler} illustrates differences in following the demonstrated manipulation.
Zero-WAM presses the stapler and then moves toward the pad with an empty gripper, whereas ICLDuo picks up the stapler and places it on the pad as demonstrated.
{This contrast suggests that \emph{ICLDuo more accurately infers the intended operation from the human demonstration and reproduces it in the robot's current scene}.}

Figure~\ref{fig:sim_scale} reveals a related error in object grounding: Zero-WAM attempts to grasp the scale itself rather than the object placed on it in the human demonstration.
{This suggests that \emph{ICLDuo more accurately grounds task-relevant objects in the current scene using the human demonstration}.}

\noindent\textbf{Failure Cases.}
On \textit{Open Microwave}, ICLDuo achieves $25.33\%$ success and
Zero-WAM achieves $59.00\%$. 
For both methods, some successful trials involve opening the microwave door through unintended interactions, as shown in Fig.~\ref{fig:sim_microwave}.
Such behavior may \emph{stem from limited exposure to relevant motions during pretraining}. On \textit{Stack Blocks Three}, one observed failure
occurs after Brain generates the intended stacking sequence. {While
placing the final block, Act knocks over the first two. \emph{The reference
contains only the head-camera view, which may make it harder to infer
the height and clearance needed for the last placement.} This suggests improving the spatial information provided by the reference video as a direction for future work, such as incorporating additional camera views or depth information.}

\subsection{Real-World Experiments}
\label{sec:realworld}

\noindent\textbf{Setup.}
We evaluate on the R1 Lite dual-arm robot using three tasks, with
$205$, $202$, and $66$ adaptation demonstrations for Selective Object
Placement, Drawing, and Blocks Alignment, respectively. All policies
are adapted on the same robot demonstrations for each task and evaluated
on the same held-out configurations over $30$ trials per method and
task. The baselines are text-conditioned $\pi_{0.5}$~\cite{black2025pi05},
its video-conditioned variant $\pi_{0.5}$-video, and
Zero-WAM~\cite{zhou2026zerowam}. The two video baselines and ICLDuo receive
human demonstrations as task inputs.

In \textit{Selective Object Placement}, the policy must choose the indicated
object and place it in the indicated compartment. Test scenes include
objects unseen during adaptation, so both choices must be grounded in
the current scene. In \textit{Drawing}, both the shape and stroke order must
match the instruction. In \textit{Blocks Alignment}, the policy must pick up a
stick and use it to push the blocks into a row. The adaptation
demonstrations cover elementary stick operations, such as pushing and
pulling, and elementary block manipulations. The evaluation tests
whether the policy can combine these operations as instructed.

\begin{table}[tbp]
\centering
\caption{Performance of real-world tasks. We report the number of training demonstrations, success rate (\%), and execution steps.}
\label{tab:realworld}
\small
\setlength{\tabcolsep}{2.5pt}
\begin{tabular*}{\linewidth}{@{\extracolsep{\fill}}lc*{4}{cc}@{}}
\toprule
\multirow{2}{*}{Task Name} & \multirow{2}{*}{\shortstack[c]{\#Demos}} & \multicolumn{2}{c}{$\pi_{0.5}$} & \multicolumn{2}{c}{$\pi_{0.5}$-video} & \multicolumn{2}{c}{Zero-WAM} & \multicolumn{2}{c}{ICLDuo} \\
\cmidrule(lr){3-4}\cmidrule(lr){5-6}\cmidrule(lr){7-8}\cmidrule(lr){9-10}
& & Succ. (\%)$\uparrow$ & \#Steps$\downarrow$ & Succ. (\%)$\uparrow$ & \#Steps$\downarrow$ & Succ. (\%)$\uparrow$ & \#Steps$\downarrow$ & Succ. (\%)$\uparrow$ & \#Steps$\downarrow$ \\
\midrule
Selective Object Placement & $205$ & $26.7$ & $392$ & $0.0$ & - & $33.3$ & $135$ & $\mathbf{73.3}$ & $\mathbf{121}$ \\
Drawing & $202$ & $16.7$ & $183$ & $6.7$ & $200$ & $36.7$ & $\mathbf{138}$ & $\mathbf{46.7}$ & $154$ \\
Blocks Alignment & $66$ & $0.0$ & - & $0.0$ & - & $33.3$ & $162$ & $\mathbf{66.7}$ & $\mathbf{130}$ \\
\bottomrule
\end{tabular*}
\end{table}

\newsavebox{\colabMicrowavePanel}
\newsavebox{\colabPlacementPanel}
\begin{figure}[tbp]
  \sbox{\colabMicrowavePanel}{%
      \begin{minipage}[t]{.45\linewidth}
    \kern0pt    \captionsetup{type=figure,justification=raggedright,singlelinecheck=false}    \input{figures/tex/sim_microwave}  \end{minipage}}%
  \sbox{\colabPlacementPanel}{%
      \begin{minipage}[t]{.52\linewidth}
    \kern0pt    \captionsetup{type=figure,justification=raggedright,singlelinecheck=false}    \input{figures/tex/real_placement}  \end{minipage}}%
  \begin{minipage}[t]{.45\linewidth}
    \usebox{\colabMicrowavePanel}\par\smallskip
      \begin{minipage}[t]{1\linewidth}
    \kern0pt    \captionsetup{type=figure,justification=raggedright,singlelinecheck=false}    \input{figures/tex/real_drawing}  \end{minipage}
  \end{minipage}\hfill
  \begin{minipage}[t]{.52\linewidth}
    \usebox{\colabPlacementPanel}\par\smallskip
      \begin{minipage}[t]{1\linewidth}
    \kern0pt    \captionsetup{type=figure,justification=raggedright,singlelinecheck=false}    \input{figures/tex/real_alignment}  \end{minipage}
  \end{minipage}
\end{figure}

\noindent\textbf{Main Results.}
Table~\ref{tab:realworld} compares success rates and execution steps
across the four policies. ICLDuo achieves the highest success rate on
all three real-world tasks.

\begin{list}{\textbullet}{
  \setlength{\leftmargin}{0pt}
  \setlength{\rightmargin}{0pt}
  \setlength{\itemindent}{1.75em}
  \setlength{\labelwidth}{0.55em}
  \setlength{\labelsep}{0.45em}
  \setlength{\listparindent}{0pt}
  \setlength{\topsep}{2pt}
  \setlength{\partopsep}{0pt}
  \setlength{\itemsep}{2pt}
  \setlength{\parsep}{0pt}
}
\item \textit{Selective Object Placement.}
ICLDuo succeeds in $73.3\%$ of trials, compared with $33.3\%$ for Zero-WAM
and $26.7\%$ for text-conditioned $\pi_{0.5}$. In
Figure~\ref{fig:real_placement}, ICLDuo and Zero-WAM pick the same object,
but only ICLDuo places it in the specified compartment. 
This suggests that \emph{ICLDuo has stronger grounding capabilities for placement targets when generalizing to new scenes}.

\item \textit{Drawing.}
ICLDuo achieves $46.7\%$ success, compared with $36.7\%$ for Zero-WAM and
$16.7\%$ for text-conditioned $\pi_{0.5}$. The triangle in
Figure~\ref{fig:real_drawing} illustrates differences in path fidelity.
ICLDuo and Zero-WAM both reproduce the triangular outline, with a
straighter right edge in the ICLDuo example. The text-conditioned
baseline does not complete the outline in this example.
{This suggests that \emph{ICLDuo better infers the intended motion and reproduces it on the robot}.}

\item \textit{Blocks Alignment.}
ICLDuo achieves $66.7\%$ success and Zero-WAM achieves $33.3\%$.
In Figure~\ref{fig:real_alignment}, ICLDuo grasps the stick and aligns the
blocks with it. Zero-WAM performs a pushing motion and leaves the
alignment incomplete. {This suggests that \emph{ICLDuo better understands the intended operation in human demonstrations and translates it into the robot's current scene}.
$\pi_{0.5}$ variants score $0\%$ on this task, suggesting that \emph{video instructions may provide more information than text instructions to support generalization to new manipulation types}.}
\end{list}

\subsection{Ablation Studies}
\label{sec:ablations}
\newsavebox{\colabControllerAblationPanel}
\newsavebox{\colabPretrainingAblationPanel}
\begin{table}[tbp]
  \sbox{\colabControllerAblationPanel}{%
    \ColabPanel{table}{.52}{tables/controller_ablation}}%
  \sbox{\colabPretrainingAblationPanel}{%
    \ColabPanel{table}{.45}{tables/pretraining_ablation}}%
  \begin{minipage}[t]{.52\linewidth}
    \usebox{\colabControllerAblationPanel}\par\smallskip
      \begin{minipage}[t]{1\linewidth}
    \kern0pt    \captionsetup{type=table,justification=raggedright,singlelinecheck=false}    \centering
\caption{Ablation of human demonstration injection in ICLDuo-Brain. IS denotes the intent score evaluated by GPT-6 about how well the generated robot video matches the demonstrated intent.}
\label{tab:brain_ablation}
\small
\setlength{\tabcolsep}{2pt}
\begin{tabular*}{\linewidth}{@{\extracolsep{\fill}}lccc@{}}
\toprule
Metric & \shortstack[c]{Joint Attention} & \shortstack[c]{Channel Concat.} & ICLDuo-Brain \\
\midrule
PSNR $\uparrow$ & $14.40$ & $14.80$ & $\mathbf{14.91}$ \\
SSIM $\uparrow$ & $0.785$ & $\mathbf{0.791}$ & $0.789$ \\
LPIPS $\downarrow$ & $0.325$ & $0.308$ & $\mathbf{0.307}$ \\
FVD $\downarrow$ & $180.63$ & $166.16$ & $\mathbf{165.29}$ \\
IS $\uparrow$ & $55.4$ & $58.1$ & $\mathbf{60.3}$ \\
\bottomrule
\end{tabular*}
  \end{minipage}
  \end{minipage}\hfill
  \begin{minipage}[t]{.45\linewidth}
    \usebox{\colabPretrainingAblationPanel}\par\smallskip
      \begin{minipage}[t]{1\linewidth}
    \kern0pt    \captionsetup{type=figure,justification=raggedright,singlelinecheck=false}    
  \centering
  \includegraphics[width=\linewidth]{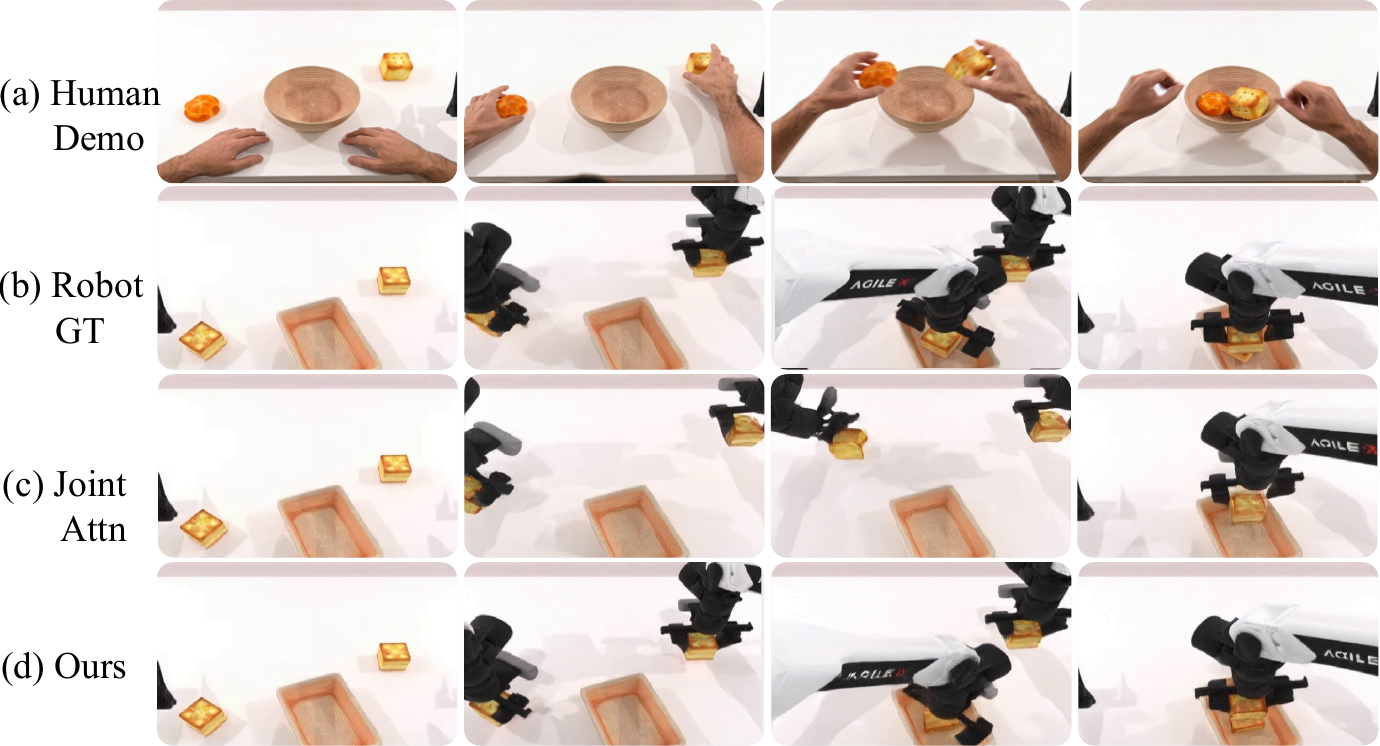}
  \caption{Qualitative comparison of methods for injecting the human demonstration.}
  \label{fig:brain_injection_visual}
  \end{minipage}
  \end{minipage}
\end{table}

We use the same RoboTwin task split as in Sec.~\ref{sec:simulation}.
We first vary the inputs to Act to assess the role of robot reference
videos, then examine robot-specific pretraining and the design of
human demonstration conditioning in Brain.

\noindent\textbf{How does the reference source matter?}
We test two direct task inputs, text and human demonstration video,
and three sources of robot reference video. Agent uses a reference
generated via GPT-6 Astra~\cite{openai2026gpt6}, ICLDuo\textsuperscript{*} uses a reference
from ICLDuo-Brain, and GT uses a recorded robot demonstration. In these
comparisons, we train Act without robot-specific pretraining.

Table~\ref{tab:controller_ablation} shows that direct human video
conditioning achieves $9\%$ mean success, compared with $4\%$ for text.
Translating the demonstration into a robot reference with Brain raises
mean success to $53\%$. {\emph{The gain is consistent with the usefulness of
expressing the demonstrated interaction in the robot's scene.} 
References from the evaluated Agent configuration yield $0\%$ success, highlighting the need to improve its ability to generate references that Act can follow.
ICLDuo-Brain can serve as a tool to address this limitation, translating human demonstrations into robot reference videos adapted to the current scene.
Recorded robot references reach $63\%$ on average. \emph{The aggregate gain suggests scope to improve the references produced by Brain.}}


\noindent\textbf{Does pretraining both modules yield complementary gains?}
We evaluate all four combinations of pretraining for Brain and Act.
The variants that skip robot-specific pretraining learn from the $43$
training tasks. Table~\ref{tab:pretraining_ablation} reports $31\%$ mean
success when both modules skip pretraining, $32\%$ with Act pretraining
alone, and $53\%$ with Brain pretraining alone. Pretraining both modules
yields the highest mean success at $60\%$.
{\emph{The largest single-module gain comes from pretraining Brain to translate human demonstrations. Pretraining Act improves the result further, and each training set can grow on its own.}}


\noindent\textbf{Does our conditioning design better preserve demonstrated intent?}
We compare joint attention over a concatenated sequence of human and
robot video tokens, channel-wise concatenation of their latents, and
channel-wise concatenation augmented with DINOv2 cross-attention. All
three variants use the same Wan initialization and train on the same
RoboTwin split without robot-specific pretraining. We measure video
quality with PSNR and SSIM~\cite{wang2004ssim}, LPIPS~\cite{zhang2018lpips},
and FVD~\cite{unterthiner2018fvd}. For Intent Score,
GPT-6~\cite{openai2026usinggpt6} rates how closely the generated
manipulation matches the human demonstration.

In Table~\ref{tab:brain_ablation}, channel-wise concatenation reduces
FVD from $180.63$ to $166.16$ and raises Intent Score from $55.4$ to
$58.1$. Adding DINOv2 cross-attention gives the lowest FVD ($165.29$)
and highest Intent Score ($60.3$) among the tested variants.
Figure~\ref{fig:brain_injection_visual} illustrates a concrete difference
in task content. The joint-attention variant omits the left arm's bread
placement, while ICLDuo-Brain depicts both placements in the demonstration.
{These results suggest that \emph{combining channel-wise concatenation with DINOv2 cross-attention better preserves the demonstrated manipulation intent during human-to-robot video translation}.}

\section{Conclusion}
\label{sec:conclusion}

We presented ICLDuo, a dual-system framework for robotic in-context learning that connects human-to-robot video translation with closed-loop execution through scene-aligned robot reference videos.
Brain learns from human--robot video pairs and Act from robot video--action trajectories, allowing their training data to scale independently.
We also introduced SceneDuo, where multiple tasks share initial scenes to encourage demonstration following.
Experiments on seven unseen RoboTwin tasks and three real-world tasks show improved overall success.
Ablations support translating demonstrations into the robot's scene and the complementary benefits of pretraining both modules.

\section*{LLM Usage Statement}

We used OpenAI ChatGPT to assist with manuscript editing, reference lookup, and LaTeX revisions. The authors are responsible for the scientific claims, experimental results, and all content of this paper.

\clearpage
{\small
\bibliographystyle{unsrtnat}
\bibliography{main}
}

\end{document}